\documentclass[manuscript,screen]{acmart}
\AtBeginDocument{%
  }
\usepackage{todonotes}
\usepackage[ruled,vlined]{algorithm2e}
\usepackage{tabularx}
\usepackage{multirow}
\newcommand{\vgap}{\vspace{1em}}
\setcopyright{acmlicensed}
\acmJournal{TSAS}
\copyrightyear{2026}
\acmYear{2026}
\acmDOI{XXXXXXX.XXXXXXX}

\begin{document}

%%
%% The "title" command has an optional parameter,
%% allowing the author to define a "short title" to be used in page headers.
\title{Quantum Range Query for Spatial--Temporal--Semantic Trajectory Data with LLM-Enriched Place Summaries}

\author{Hao Li}
\affiliation{%
  \institution{National University of Singapore}
  \country{Singapore}}

\author{Zhihang Liu}
\affiliation{%
  \institution{The Chinese University of Hong Kong}
  %\city{Madison}
  \country{Hong Kong}
}
%\email{zhihangliu@link.cuhk.edu.hk}

\author{Jinlin Wu}
\affiliation{%
  \institution{The Hong Kong University of Science and Technology (Guangzhou)}
  \country{China}
  }
%\email{jwu923@connect.hkust-gz.edu.cn}

\author{Xiao Huang}
\affiliation{%
  \institution{Emory University}
  \country{USA}
  }

% Define a concise author list to be used in the page headers
\renewcommand{\shortauthors}{Li et al.}

%%
%% The abstract is a short summary of the work to be presented in the
%% article.

\begin{abstract}

Efficient range querying is fundamental to large-scale trajectory data analysis, yet classical spatial indexes remain constrained by the cost of identifying and retrieving matching records. Emerging quantum algorithms offer new opportunities for accelerating data retrieval, but their application to multidimensional spatial--temporal--semantic trajectory data remains underexplored. This paper introduces Quantum Range Query (QRQ), a hybrid quantum--classical framework that integrates classical spatial indexing with quantum search and LLM-enriched place semantics. QRQ extends three established index structures, namely KD-tree, packed R-tree, and TB-tree, by combining classical geometric pruning with quantum random-access memory (QRAM) and amplitude amplification to prepare matching records in quantum superposition. An additional semantic layer incorporates hierarchical place categories and LLM-generated place summaries to support spatial--temporal--semantic retrieval. Experiments on four urban trajectory datasets from Beijing, Shenzhen, Rome, and San Francisco demonstrate a median $31.2\times$ speedup for spatial--temporal queries, with 105 of 108 configurations outperforming classical baselines under the ideal QRAM model. Semantic QRQ further achieves speedups in 83.4\% of evaluated configurations, although performance varies with semantic selectivity and index structure. Our findings reveal that quantum advantage depends critically on geometric pruning, query selectivity, and the availability of internal-node semantic witnesses. These results establish a foundation for exploring quantum-assisted trajectory databases and more efficient geospatial retrieval, while highlighting the need for practical QRAM implementations and end-to-end validation. QRQ is written C++ and the python implementation is available at \url{https://pypi.org/project/qrange/0.3.0/}

\end{abstract}

%%
%% The code below is generated by the tool at http://dl.acm.org/ccs.cfm.
%% Please copy and paste the code instead of the example below.
%%


%%
%% Keywords. The author(s) should pick words that accurately describe
%% the work being presented. Separate the keywords with commas.

%%
%% This command processes the author and affiliation and title
%% information and builds the first part of the formatted document.
\maketitle

\section{Introduction} \label{sec:intro}

Spatiotemporal trajectories serve as a fundamental record of human mobility, transportation, and environmental dynamics~\cite{gonzalez2008mobility,song2010predictability}. A trajectory is a time-ordered sequence of spatial samples $p=(x,y,t)$, supporting core database operations such as range, nearest-neighbor, similarity, and spatiotemporal aggregation queries~\cite{zheng2015trajectory}. Among these, the range query is a foundational exact operation: given a spatial--temporal window $Q$, it retrieves all trajectory segments intersecting $Q$. Consequently, range-query efficiency directly affects almost all downstream location-based and mobility analyses.

As trajectory datasets grow, sequential scanning becomes computationally prohibitive. Tree-based spatial indexes remain the standard solution: the R-tree~\cite{guttman1984r}, R$^*$-tree~\cite{beckmann1990rstar}, packed R-tree~\cite{leutenegger1997str}, and KD-tree~\cite{bentley1975multidimensional} support trajectory range queries through hierarchical spatial pruning, while the Spatio-Temporal R-tree and Trajectory-Bundle tree (TB-tree) extend these ideas to moving objects by preserving temporal extent and trajectory identity~\cite{pfoser2000novel}. Modern database systems such as HERMES and MobilityDB further integrate trajectory-aware operators into database engines~\cite{pelekis2008hermes,zimanyi2020mobilitydb}. Nevertheless, classical range querying remains costly: even after pruning, qualifying entries must still be visited and materialized, commonly yielding a cost of $O(\log N+k)$ for $k$ reported results. Overlapping spatial bounds can further increase the number of candidates that must be examined.

Quantum algorithms offer a promising opportunity to accelerate range query processing. Grover's algorithm replaces classical enumeration with amplitude amplification~\cite{grover1997quantum}, while quantum random-access memory (QRAM) provides a model for coherent access to memory locations~\cite{giovannetti2008quantum}. Recent research has further highlighted the potential of quantum computing for spatial applications, including gate-based algorithms, quantum annealing, and hybrid quantum--classical optimization~\cite{magdy2025quantumspatial,magdy2026quantumvision}. Building on these primitives, the quantum B$+$ tree demonstrates that a range result can instead be prepared as a quantum state, avoiding explicit enumeration during the quantum phase~\cite{liu2024quantumbptree}. 

However, trajectories are intrinsically multidimensional, and spatial indexes such as R-trees contain overlapping bounding regions rather than the disjoint ordered intervals assumed by a B$+$ tree. Extending quantum range querying to trajectory indexes therefore requires preserving classical geometric pruning while defining a regular quantum address space over multidimensional index nodes and their physical slots. A second challenge for spatial--temporal--semantic range query lies in bridging trajectory geometry with place semantics. Trajectories increasingly carry information about visited POIs, activities, land use, and contextual place characteristics. Existing semantic search and keyword query methods make such information searchable through keywords, tags, and place-based summary ~\cite{hu2013geo,guting2015symbolictrajectory,cong2012trajectorykeyword,zheng2017activitykeyword,zheng2019activitytrajectory}. This representation is effective for structured queries but limited for natural-language intent. Recent LLM-based geospatial systems, including GeoGPT and related frameworks, show that language models can interpret natural-language requests and connect them with geospatial data and tools~\cite{zhang2024geogpt,zhang2024bbgeogpt,lia2025gdqa}. Yet these systems mainly address semantic interpretation, question answering, or workflow orchestration rather than providing a dedicated, index-level mechanism for retrieving trajectory records under joint spatial, temporal, and semantic information.

\begin{figure*}[!ht]
  \centering
  \includegraphics[width=0.9\textwidth]{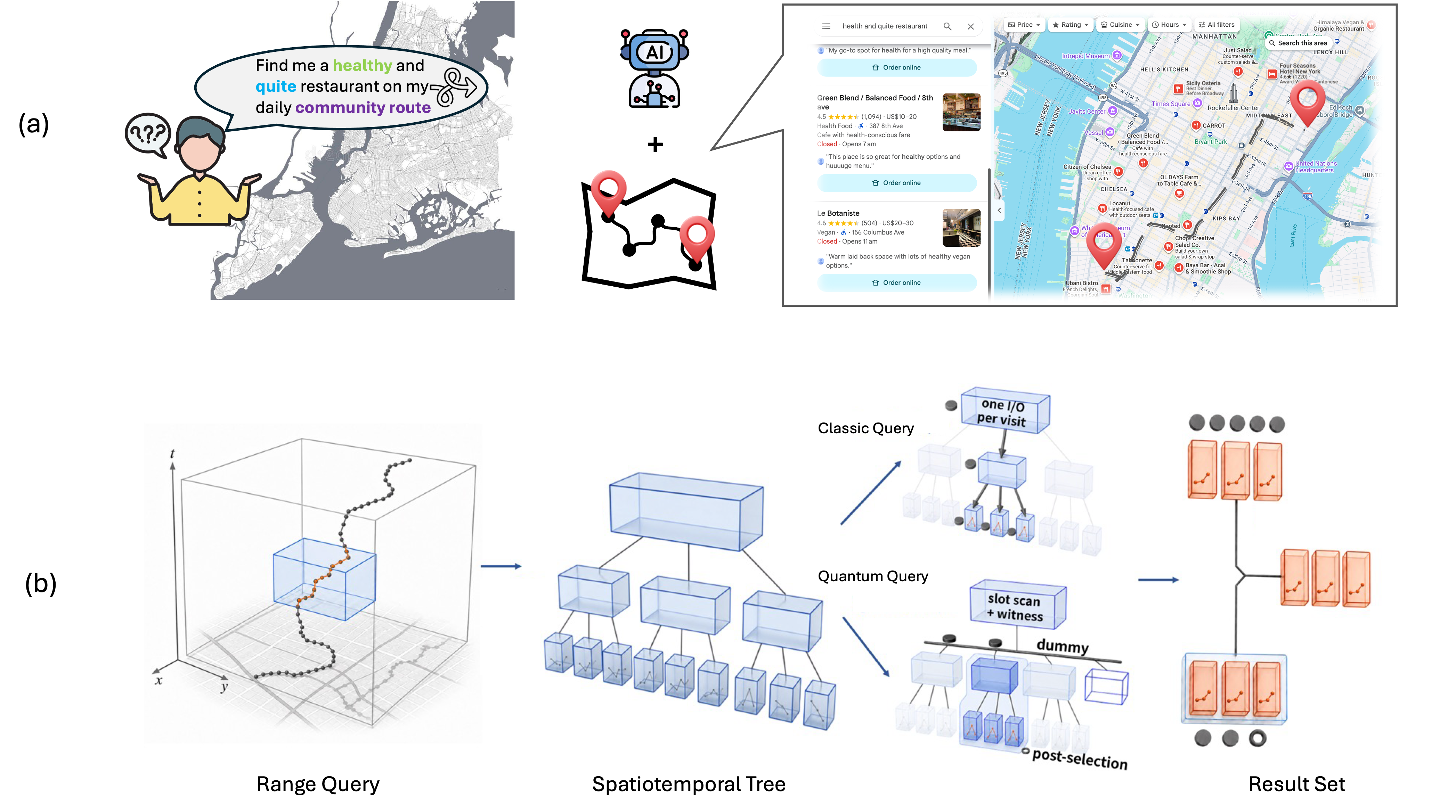}
  \vgap
  \caption{Overview of the Quantum Range Query (QRQ) framework: (a)~offline LLM-enriched place summarization for natural-language queries, and (b)~hybrid classical tree pruning and QRAM-based quantum range query.}
  \Description{Two-part schematic of QRQ. Panel (a) illustrates mapping a user's natural-language place request to LLM-enriched venue summaries on an urban map. Panel (b) contrasts classical node-by-node traversal over a 3D spatiotemporal tree against QRQ slot scanning with internal witnesses and post-selection to prepare matching trajectory segments.}
  \label{fig:method}
\end{figure*}

In this paper, we introduce \textbf{Quantum Range Query (QRQ)}, a hybrid quantum--classical query framework that extends the quantum range-query paradigm to packed R-trees, TB-trees, and KD-trees. As shown in Figure \ref{fig:method}, the classical stage performs exact index pruning; the quantum stage uses QRAM, superposition, and reversible predicate oracles to search the surviving physical slots and prepare the result as a quantum state. Explicit padding slots provide a regular address space across nodes with varying occupancy. Moreover, we address the semantic gap with a dedicated layer of LLM-enriched place summaries. For each place associated with a trajectory, an LLM generates a compact textual description of its functional and contextual characteristics. These summaries serve as persistent offline metadata rather than query-time generated answers, allowing natural-language intent to be mapped to semantic constraints while preserving deterministic spatial--temporal filtering.  Empirically, we evaluate QRQ across four urban trajectory datasets from Beijing, Shenzhen, Rome, and San Francisco. Under the ideal QRAM query model, spatial--temporal QRQ achieves a median $31.2\times$ speedup across 108 configurations ($105/108 > 1\times$), while semantic QRQ preserves quantum advantage in $83.4\%$ of $1{,}458$ evaluated configurations. These results characterize query-model data-access acceleration rather than end-to-end runtime on contemporary quantum hardware.

Our preliminary work introduced the draft concept of QRQ and explored quantum extensions of classical trajectory indexes~\cite{li2026towardsqrq}. Building on this foundation, the present study extends QRQ to spatial--temporal--semantic trajectory retrieval with LLM-enriched place summaries. Beyond the initial feasibility evaluation, we systematically examine three QRQ variants across four large-scale urban trajectory datasets, investigate how semantic selectivity and internal-node witnesses influence quantum advantage, and assess the implications for geospatial retrieval and urban computing. This extended study provides a more comprehensive evaluation of the opportunities and limitations of quantum-assisted trajectory querying.

In summary, the main contributions of this work are threefold:
\begin{enumerate}
    \item We introduce a hybrid QRQ framework for spatial--temporal--semantic trajectory data, enabling exact retrieval of matching records in quantum superposition.
    \item We develop three QRQ variants based on packed R-tree, TB-tree, and KD-tree, combining classical spatial pruning with quantum search to achieve a median $31.2\times$ modeled speedup across four urban trajectory datasets.
    \item We design an offline LLM-enriched place summary layer that connects natural-language place semantics with deterministic spatial--temporal trajectory range query.
\end{enumerate}

\section{Related Work}
\label{sec:related_work}

\subsection{Spatiotemporal Trajectory Indexing and Range Querying}
Trajectory range query builds on spatial access methods, but trajectory objects introduce temporal continuity and object identity that are not present in ordinary point or polygon databases. The R-tree~\cite{guttman1984r} established the minimum-bounding-rectangle hierarchy as a general mechanism for spatial window and intersection search, while the R$^*$-tree~\cite{beckmann1990rstar} improved the organization of bounding rectangles by explicitly reducing area, margin, and overlap. KD-trees provide a complementary partition-based alternative for multidimensional points~\cite{bentley1975multidimensional}, and packed STR constructions improve locality for static indexes through bulk loading~\cite{leutenegger1997str}. These structures remain the basic geometric substrates for a large class of trajectory indexing systems.

A trajectory, however, is not merely a set of independent spatial segments. Pfoser et al.~\cite{pfoser2000novel} demonstrated this distinction by introducing the STR-tree and TB-tree, which explicitly account for the temporal extent and trajectory identity of moving objects. This work established a useful design pattern for trajectory databases: use bounding representations to prune the search space while preserving enough trajectory structure to reconstruct or refine candidate movement. Subsequent moving-object systems translated these ideas into query languages and database implementations. HERMES integrated trajectory-specific query processing into a database engine~\cite{pelekis2008hermes}, while MobilityDB incorporated moving-object types and spatiotemporal operators into PostgreSQL/PostGIS~\cite{zimanyi2020mobilitydb}. Distributed MobilityDB further demonstrated declarative distribution of trajectory range, temporal, and spatiotemporal queries across multiple database instances~\cite{bakli2020distributed}.

An important recent direction revisits the index representation itself. Schoemans et al.~\cite{schoemans2024mgist} show that a single bounding entry can be inadequate for long or geometrically complex trajectories: decomposing a trajectory into multiple index entries can substantially improve filtering for point, range, and nearest-neighbor queries. This observation is especially relevant to QRQ because the effectiveness of the quantum stage depends on the density of the candidate set after classical pruning. In our setting, the classical index therefore remains responsible for exact geometric filtering, while the quantum component operates on the physical node slots exposed by that index. This differs from designing a new trajectory index from scratch: QRQ is intended as an execution layer that can be attached to established spatial index (e.g., R-tree-, TB-tree-, and KD-tree-style) structures.

Classical range query also has a fundamental output-sensitive cost. For a one-dimensional ordered index, a range query is commonly characterized as $O(\log N+k)$, where $k$ is the number of reported records, where multidimensional trajectory indexes replace the simple interval with intersection predicates and may additionally incur false positives caused by overlapping bounding regions. Classical rang query approaches can reduce, but do not eliminate, this candidate and result enumeration cost. In this context, QRQ targets precisely this efficiency bottleneck by retaining the classical pruning phase and replacing sequential inspection of a dense candidate region with quantum search over regularly addressed node or payload slots.

\subsection{LLM-Enabled Geospatial Retrieval and Semantic Search}
Geospatial retrieval has traditionally connected geographic entities with textual descriptions through toponym recognition, place-name disambiguation, spatial knowledge graphs, and geographic question answering~\cite{purves2011geographic,purves2018geographic,battle2011geosparql,mai2020se}. A parallel trajectory literature has made semantics queryable by attaching keywords, activities, or contextual labels to movement. Symbolic trajectory models formalize higher-level trajectory semantics and support semantic operations~\cite{hu2013geo,guting2015symbolictrajectory}, while Cong et al.~\cite{cong2012trajectorykeyword} introduced a hybrid spatial--keyword index for trajectories with text annotations. Activity-trajectory research subsequently combined geographic proximity with semantic relevance and popularity~\cite{zheng2017activitykeyword,zheng2019activitytrajectory}, and temporal--semantic search further demonstrated the utility of jointly filtering trajectories by time and meaning~\cite{wu2023stksti}. These studies establish that semantics can be incorporated into trajectory retrieval, but their semantic vocabularies are generally explicit: keywords, tags, ontology classes, or manually defined activity categories.

Large Language Models (LLMs) change the interface to this semantic layer by allowing place meaning to be expressed in natural language. GPT-style language models provide broad contextual representations, and geospatial systems such as GeoGPT use LLMs to interpret natural-language instructions and orchestrate GIS tools for data collection, spatial query, and analysis~\cite{zhang2024geogpt}. BB-GeoGPT further develops GIS-specific language-model capabilities through domain-oriented training and benchmarks~\cite{zhang2024bbgeogpt}. Knowledge-graph-assisted question answering extends the same direction by grounding language-model interpretation in explicit geographic entities and relations~\cite{lia2025gdqa}. In short, these systems indicate that natural language is becoming a practical front end for geospatial retrieval, but they primarily address intent interpretation, tool selection, question answering, or workflow generation rather than the low-level execution of exact trajectory range queries.

A related body of work uses LLMs to model mobility and place choice. Recent methods incorporate geographic coordinates and POI transition structure into language-model representations for next-POI recommendation~\cite{liu2026gaellm}, while LLM question--answering has also been used to derive more interpretable POI representations from user histories~\cite{chen2024qapoi}. More directly, Xie et al.~\cite{xie2026languagegeo} recently investigated natural-language retrieval over a large, heterogeneous geospatial database and showed that LLM agents can navigate data hierarchies to identify relevant geographic features. These studies are valuable because they demonstrate that language models can expose latent, contextual notions of place and bridge natural-language intent with geospatial resources. Nevertheless, they primarily address candidate discovery, recommendation, or data-layer selection; they do not solve the database problem of efficiently locating all trajectory records satisfying simultaneous spatial and temporal predicates.

Herein, our LLM-enriched place summary follows a deliberately different role. For each place associated with a trajectory record, an LLM converts heterogeneous descriptive information into a compact textual summary that can express attributes such as function, character, activities, accessibility, or contextual associations. The summary is generated offline and attached to the place as persistent semantic metadata; it is not generated during query execution. s shown in Figure \ref{fig:method}, a natural-language request can therefore be mapped to a semantic predicate while the underlying trajectory query remains exact with respect to its spatial and temporal dimensions. QRQ then provides the execution mechanism for combining this enriched semantic layer with large-scale trajectory range search.

\subsection{Emerging Quantum Data Structures and Algorithms for Spatial Computing}
Quantum search provides a fundamentally different computational model for data retrieval. Grover's algorithm showed that amplitude amplification can locate marked items in an unstructured search space with a quadratic reduction in the number of oracle evaluations~\cite{grover1997quantum}; broader surveys place such search within a larger family of quantum algorithms with potential relevance to data-intensive computation~\cite{montanaro2016quantum}. For database-style applications, the crucial memory-access abstraction is QRAM, which supports coherent access to data addressed by a quantum register~\cite{giovannetti2008quantum}. These primitives alone, however, do not constitute a spatial index: obtaining useful query complexity requires combining quantum search with a data structure that preserves the locality and pruning properties of the database.

The quantum B$+$ tree provides an important first example of this combination. Liu et al.~\cite{liu2024quantumbptree} formulate a quantum range-query problem in which the answer is represented as a quantum state rather than explicitly enumerated as a classical list. Their hybrid quantum--classical algorithm exploits the tree structure for navigation and QRAM for superposition-based access, yielding a logarithmic dependence on the number of records for the static one-dimensional case and extensions to multidimensional range queries. This result establishes the key premise of the present work: the classical $k$-dependent output cost can be reformulated when the desired output is a quantum state. It also suggests that existing database index layouts can be treated as structured address spaces for quantum search.

Spatial computing introduces additional difficulties that are absent from an ordered B$+$ tree. R-trees and related spatial indexes organize records using multidimensional bounding regions that may overlap; TB-trees additionally preserve trajectory continuity and temporal ordering; and KD-trees recursively partition a multidimensional domain. Consequently, the query condition is often an intersection predicate over several dimensions rather than a single ordered-key interval. A direct transplantation of the quantum B$+$ tree is therefore insufficient. An initial application of this paradigm to trajectory data was presented by Li et al.~\cite{li2026towardsqrq}, who first introduced QRQ for spatial--temporal trajectory retrieval using quantum extensions of packed R-tree, TB-tree, and KD-tree indexes. Their preliminary experiments demonstrated the potential of hybrid classical pruning and QRAM-based retrieval. The present work extends this foundation by incorporating semantic-aware indexing, LLM-enriched place representations, and a broader four-city evaluation of the conditions governing quantum advantage.

This positioning distinguishes QRQ from both generic quantum search and recent quantum data-structure work. The contribution is not to use Grover search over an unindexed trajectory table, which would discard the spatial locality encoded by decades of index design. Nor is it to claim that current quantum hardware executes large trajectory databases end-to-end. Rather, QRQ is a hybrid query-processing architecture in the QRAM model: classical indexing performs deterministic geometric pruning, quantum search accelerates the remaining candidate-selection operation, and the returned answer is represented in quantum superposition. By combining this execution model with LLM-enriched place semantics, the proposed framework connects three previously separate layers of geospatial computing---classical trajectory indexing, natural-language semantic retrieval, and quantum data access.

\section{Methodology}
\label{sec:methodology}

In this paper, we propose QRQ, a hybrid quantum--classical framework for spatial--temporal--semantic trajectory retrieval. As illustrated in Fig.~\ref{fig:method}, QRQ combines classical index pruning with quantum candidate retrieval. The classical stage identifies relevant trajectory regions using established spatial--temporal indexes, while the quantum stage evaluates the remaining candidates in superposition. An additional semantic layer incorporates structured place attributes and LLM-enriched descriptions without changing the underlying retrieval procedure. QRQ is written C++ and the python implementation is available at \url{https://pypi.org/project/qrange/0.3.0/}

\subsection{Problem Formulation}
\label{sec:problem}

Let $\mathcal{D}=\{r_1,\ldots,r_N\}$ denote a trajectory dataset containing $N$ records. Each record $r_i$ represents a trajectory segment connecting two consecutive observations $(x,y,t)$, together with its unique identifier and optional semantic attributes. For indexing, each segment is represented by a three-dimensional minimum bounding box (MBR), while its original geometry is retained for exact intersection testing.

A spatial--temporal--semantic range query is defined as $R=(B,S)$, where $B$ denotes a spatial--temporal query window and $S$ is an optional semantic predicate. The exact answer set is
\begin{equation}
\mathcal{A}(R)=
\left\{
r_i\in\mathcal{D}:
\mathrm{seg}_i\cap B\neq\emptyset
\land S(r_i)
\right\},
\label{eq:answer_set}
\end{equation}
where $S(r_i)=1$ for queries without semantic constraints. Spatial-only, temporal-only, and combined spatial--temporal queries are represented by selecting the corresponding dimensions of $B$.

Unlike classical range reporting, which explicitly enumerates matching records, QRQ aims to prepare their normalized quantum superposition:
\begin{equation}
|\Psi_R\rangle=
\frac{1}{\sqrt{k}}
\sum_{r_i\in\mathcal{A}(R)}
|\mathrm{id}_i\rangle,
\label{eq:answer_state}
\end{equation}
where $k=|\mathcal{A}(R)|>0$. The resulting state can serve as input to subsequent quantum operations. If all matching records must be returned classically, an additional output cost of at least $\Omega(k)$ remains unavoidable.

QRQ separates query execution into a classical control stage and a quantum retrieval stage. The former exploits geometric and semantic index summaries to reduce the candidate population, while the latter uses coherent memory access and quantum search to prepare the answer state.

\subsection{Quantum Index Representation}
\label{sec:quantum_index}

As mentioned, QRQ extends three established spatial--temporal indexes: packed R-tree, TB-tree, and KD-tree. Their classical structures and routing rules are preserved, while node entries and trajectory records are made accessible through QRAM.

Let $b$ denote the maximum node capacity and $v$ a node identifier. Each physical slot is assigned a unique address $a(v,j)=vb+j$, where $0\leq j<b$. Unused slots are explicitly marked invalid, providing a regular address space across nodes with different occupancy.

We define two coherent memory-access operations:
\begin{equation}
\begin{aligned}
\mathcal{Q}_0:
|a\rangle|0\rangle
&\mapsto |a\rangle|C(a)\rangle,\\
\mathcal{Q}_1:
|a\rangle|0\rangle
&\mapsto |a\rangle|P(a)\rangle,
\end{aligned}
\label{eq:qram_oracles}
\end{equation}
where $C(a)$ contains child-node information and $P(a)$ contains leaf payloads. These operations are implemented as reversible loads, allowing auxiliary data to be uncomputed after predicate evaluation.

The index additionally maintains the number of valid descendant records for each node. These counts support candidate-state preparation when frontier nodes contain different numbers of records. Under the ideal classical-write, quantum-read QRAM model~\cite{giovannetti2008quantum,liu2024quantumbptree}, coherent memory accesses are counted as model I/O operations. Physical QRAM construction, fault-tolerant gates, and hardware latency are not assumed to have constant cost.

QRQ is implemented using three index variants, each providing a different organization of the candidate search space:

\begin{itemize}
    \item \textbf{Packed R-tree-based QRQ:} Trajectory segments are organized through hierarchical MBRs, with spatial locality improved by bulk loading~\cite{guttman1984r,leutenegger1997str}. Classical traversal prunes disjoint MBRs and identifies contained subtrees for quantum retrieval. Overlapping bounding regions may increase the candidate population and reduce pruning efficiency.

    \item \textbf{TB-tree-based QRQ:} Trajectory segments are grouped according to trajectory identity and temporal continuity~\cite{pfoser2000novel}. Each node maintains spatial--temporal bounds, while leaf entries preserve trajectory identifiers and segment order. This structure supports trajectory-aware filtering, although preserving trajectory continuity may limit spatial clustering and increase candidate overlap.

    \item \textbf{KD-tree-based QRQ:} Trajectory segments are indexed through recursive partitioning of the spatial--temporal domain~\cite{bentley1975multidimensional}. Its disjoint partition regions support geometric pruning and can reduce redundant traversal. However, segments crossing partition boundaries still require conservative geometric bounds and exact intersection testing.
\end{itemize}

All three variants follow the same quantum retrieval procedure described in Algorithm~\ref{alg:generic-qrange}. Their classical index structures determine the candidate frontier, while the shared QRAM-based preparation and predicate oracle identify qualifying records in quantum superposition. As a result, differences in quantum advantage arise from the interaction between index organization, candidate density, and query selectivity, rather than from different quantum search algorithms.

\subsection{Quantum Range Query}
\label{sec:quantum_query}

As summarized in Algorithm~\ref{alg:generic-qrange}, QRQ combines classical index pruning with quantum candidate retrieval. The same procedure applies to the packed R-tree, TB-tree, and KD-tree variants, which differ in their classical indexing and pruning strategies.

In the classical stage, QRQ discards nodes whose bounding regions do not intersect the query window $B$. Fully contained nodes are retained, while partially intersecting nodes are further examined to construct a candidate frontier $\mathcal{C}$. This frontier covers all qualifying records without requiring their individual enumeration.

In the quantum stage, let $\mathcal{R}(\mathcal{C})$ denote the valid candidate records, with $m=|\mathcal{R}(\mathcal{C})|$. QRQ prepares their uniform superposition:
\begin{equation}
|\psi_{\mathrm{cand}}\rangle=
\frac{1}{\sqrt{m}}
\sum_{r_i\in\mathcal{R}(\mathcal{C})}
|\mathrm{id}_i\rangle.
\label{eq:candidate_state}
\end{equation}
To ensure equal amplitudes, state preparation accounts for unequal subtree sizes using valid descendant counts. Padding entries are excluded, and the preparation cost is included in the quantum query model.

A reversible predicate oracle then marks records satisfying the exact spatial--temporal--semantic query:
\begin{equation}
\mathcal{O}_R
|\mathrm{id}_i\rangle|b\rangle
=
|\mathrm{id}_i\rangle
|b\oplus\chi_R(r_i)\rangle,
\label{eq:query_oracle}
\end{equation}
where $\chi_R(r_i)=1$ if $r_i$ satisfies both the geometric and semantic constraints. For $k>0$ qualifying records, direct post-selection succeeds with probability $k/m$, requiring $O(m/k)$ expected attempts. Amplitude amplification reduces the expected number of oracle iterations to $O(\sqrt{m/k})$~\cite{grover1997quantum}.

\begin{algorithm}[!htp]
\caption{Quantum Range Query (QRQ) Algorithm}
\label{alg:generic-qrange}
\KwIn{Index $I$, query $R=(B,S)$, QRAM oracles $\mathcal{Q}_0,\mathcal{Q}_1$}
\KwOut{Answer state $|\Psi_R\rangle$ or an empty-result indication}

\tcp{Stage 1: Classical pruning}
$F\leftarrow\{\mathrm{root}(I)\}$,
$\mathcal{C}\leftarrow\emptyset$\;

\While{$F\neq\emptyset$}{
    Remove node $v$ from $F$\;
    \If{$\mathrm{box}(v)\cap B=\emptyset$
        \textbf{or} \textsc{SemanticReject}$(v,S)$}{
        \textbf{continue}\;
    }
    \eIf{$\mathrm{box}(v)\subseteq B$ or $v$ is a leaf}{
        $\mathcal{C}\leftarrow\mathcal{C}\cup\{v\}$\;
    }{
        Add $\mathrm{Children}(v)$ to $F$\;
    }
}

\tcp{Stage 2: Quantum retrieval}
$m\leftarrow|\mathcal{R}(\mathcal{C})|$\;
\If{$m=0$}{\Return empty result\;}

Prepare $|\psi_{\mathrm{cand}}\rangle
=U_{\mathcal{C}}|0\rangle$
using valid descendant counts and QRAM\;

Apply $\mathcal{O}_R$ to mark qualifying records\;
Use post-selection or amplitude amplification
to obtain $|\Psi_R\rangle$\;

\Return $|\Psi_R\rangle$ upon success,
or report no match under the specified
empty-query detection procedure\;
\end{algorithm}

Let $P(R)$ denote classical pruning cost and $A(R)$ the cost of one quantum preparation and predicate-evaluation iteration. The expected QRQ costs are formulated:
\begin{equation}
\begin{aligned}
T_{\mathrm{PS}}(R)
&=P(R)+O\left(A(R)\frac{m}{k}\right),\\
T_{\mathrm{AA}}(R)
&=P(R)+O\left(A(R)\sqrt{\frac{m}{k}}\right).
\end{aligned}
\label{eq:query_complexity}
\end{equation}
These bounds apply to non-empty queries under the assumed coherent state-preparation model. Empty queries require separate detection, while classical enumeration of all matching records incurs an additional output cost.

As for the experiments, QRQ speedup is measured using modeled data-access costs under the ideal QRAM assumption:
\begin{equation}
\eta(R)=\frac{C^{\star}(R)}{Q(R)},
\label{eq:qrq_speedup}
\end{equation}
where $C^{\star}(R)$ is the cost of the strongest applicable classical reference plan and $Q(R)$ is the modeled QRQ cost. The reported speedups characterize quantum query efficiency rather than execution time on physical quantum hardware.

\subsection{LLM Place Enrichment and Semantic QRQ}
\label{sec:semantic_qrq}

To support queries beyond spatio-temporal range, QRQ incorporates persistent semantic attributes derived from mobility records, place categories, and LLM-enriched place descriptions. Herein, semantic enrichment is performed offline, while query execution follows the same classical pruning and quantum retrieval procedure.

\textbf{LLM-enriched place summary:}
For each place, available metadata include its name, category, geographic context, and textual descriptions. An LLM generates a concise summary of its functional characteristics and associated activities. The summary is subsequently encoded into a semantic embedding and linked to the relevant trajectory records. We retain both hierarchical categories and embeddings to support structured and descriptive queries. The experiments use Qwen2.5-32B-Instruct~\cite{qwen2024qwen25}, served through vLLM~\cite{kwon2023vllm} at temperature 0, and multilingual E5-small~\cite{wang2024me5} for embedding generation.

\textbf{Semantic-aware index pruning:}
QRQ supports two complementary semantic representations. Hierarchical categories are encoded as integer codes and incorporated either as an additional index dimension or as node-level category summaries. A node is rejected when none of its descendant categories matches the query. For a geometrically contained node, a non-empty intersection between the descendant category set and the requested categories provides an existence witness: at least one descendant satisfies both geometric and categorical constraints.

Embedding predicates provide a more flexible representation of place meaning. Given a query embedding $\mathbf{q}$ and threshold $\tau$, a record satisfies the semantic condition when
\begin{equation}
\langle\mathbf{q},\mathbf{e}_i\rangle\geq\tau,
\label{eq:embedding_semantics}
\end{equation}
where $\mathbf{e}_i$ denotes its associated place embedding. Node-level embedding bounds support conservative rejection of subtrees whose maximum possible similarity falls below $\tau$. Unlike category summaries, these bounds generally certify absence rather than the existence of a matching record. Embedding and hybrid predicates therefore retain exact record-level evaluation.

\textbf{Semantic QRQ execution:}
Natural-language requests are compiled into a spatial--temporal window $B$ and a categorical, embedding-based, or hybrid predicate $S$. The resulting query $R=(B,S)$ is processed by Algorithm~\ref{alg:generic-qrange}. During classical pruning, semantic summaries eliminate irrelevant subtrees and may provide valid existence witnesses. The quantum stage then evaluates the complete predicate over the remaining candidates and prepares the answer state defined in Eq.~\ref{eq:answer_state}.

The effect of semantic filtering is determined by both the reduction in candidate records and the number of qualifying answers. Let $k_{\mathrm{geo}}$ and $k_S$ denote the geometric and semantic answer counts, respectively. Semantic selectivity is
\begin{equation}
\sigma_{\mathrm{sem}}=
\frac{k_S}{k_{\mathrm{geo}}},
\label{eq:semantic_selectivity}
\end{equation}
for $k_{\mathrm{geo}}>0$. Lower semantic selectivity generally increases quantum search overhead unless semantic pruning also reduces the candidate population.

To quantify the retained quantum advantage, we additionally define
\begin{equation}
\phi=
\frac{\eta_{\mathrm{full}}}{\eta_{\mathrm{sp}}},
\label{eq:semantic_retention}
\end{equation}
where $\eta_{\mathrm{full}}$ and $\eta_{\mathrm{sp}}$ are the semantic and spatial-only speedups on the same query windows. This distinction allows the experiments to examine how semantic specificity, index structure, and internal-node witnesses influence QRQ performance.

Importantly, exactness refers to the stored trajectory geometry and compiled semantic predicate. LLM-generated descriptions and natural-language interpretation may introduce semantic uncertainty, but they do not alter the deterministic correctness criterion of the resulting range query.

\section{Experiments} 
\label{sec:experiments}

\subsection{Trajectory Datasets and Settings}
\label{sec:setup}

We evaluate the proposed QRQ framework across four open urban trajectory datasets. Below, we describe the trajectory corpora, offline LLM-based place enrichment, and QRQ evaluation settings.

\textbf{Trajectory datasets:} We evaluate QRQ on four urban trajectory datasets from Beijing, Shenzhen, Rome, and San Francisco, representing diverse mobility regimes and data scales (Table~\ref{tab:corpora}). Specifically, the Beijing dataset uses GeoLife, comprising 3.97 million GPS segments from individual travel trajectories~\cite{zheng2008understanding,zheng2010geolife}. The Shenzhen dataset contains 161.75 million taxi segments, while the Rome and San Francisco datasets contain 19.91 million and 9.86 million taxi segments, respectively~\cite{bracciale2014roma,piorkowski2009cabspotting}. Each trajectory is represented by consecutive GPS observations with spatial coordinates and timestamps, providing a consistent basis for spatial--temporal range querying.

\textbf{LLM-based place and semantic enrichment:} We enrich trajectory records with mobility and place semantics, including transport modes, taxi occupancy, and nearby OpenStreetMap (OSM) place categories organized into hierarchical semantic labels. For LLM-based enrichment, we use Qwen2.5-32B-Instruct~\cite{qwen2024qwen25}, served through vLLM~\cite{kwon2023vllm}, to generate concise place summaries from venue names, categories, geographic context, and available activity or review cues. Each summary captures place functions and supporting evidence while explicitly flagging unsupported attributes. We then use multilingual E5-small~\cite{wang2024me5} to encode three representations, namely basic metadata ($E_{\mathrm{base}}$), raw descriptions ($E_{\mathrm{raw}}$), and LLM-enriched summaries ($E_{\mathrm{llm}}$), then evaluating their semantic retrieval quality via F1-score and AUROC.

\textbf{QRQ evaluation settings:} We evaluate QRQ across three classic spatial index structures: packed R-tree, TB-tree, and KD-tree. Spatial, temporal, and combined spatial--temporal queries are tested at target selectivities of $0.1\%$, $1\%$, and $5\%$, using identical query windows for classical and quantum methods. Performance is measured by modeled data-access costs under the ideal QRAM assumption, with speedup defined as the ratio of classical to quantum I/O costs. For semantic QRQ, we examine category-based, embedding-based, and hybrid predicates, focusing on semantic selectivity and internal-node existence witnesses.

To assess natural-language query compilation, we additionally evaluate 20 query intents across the four trajectory datasets. Then compiled categories and spatial windows are compared against reference specifications using Jaccard similarity and intersection over union (IoU), respectively.

\begin{figure}[!htp]
  \centering
  \includegraphics[width=\linewidth]{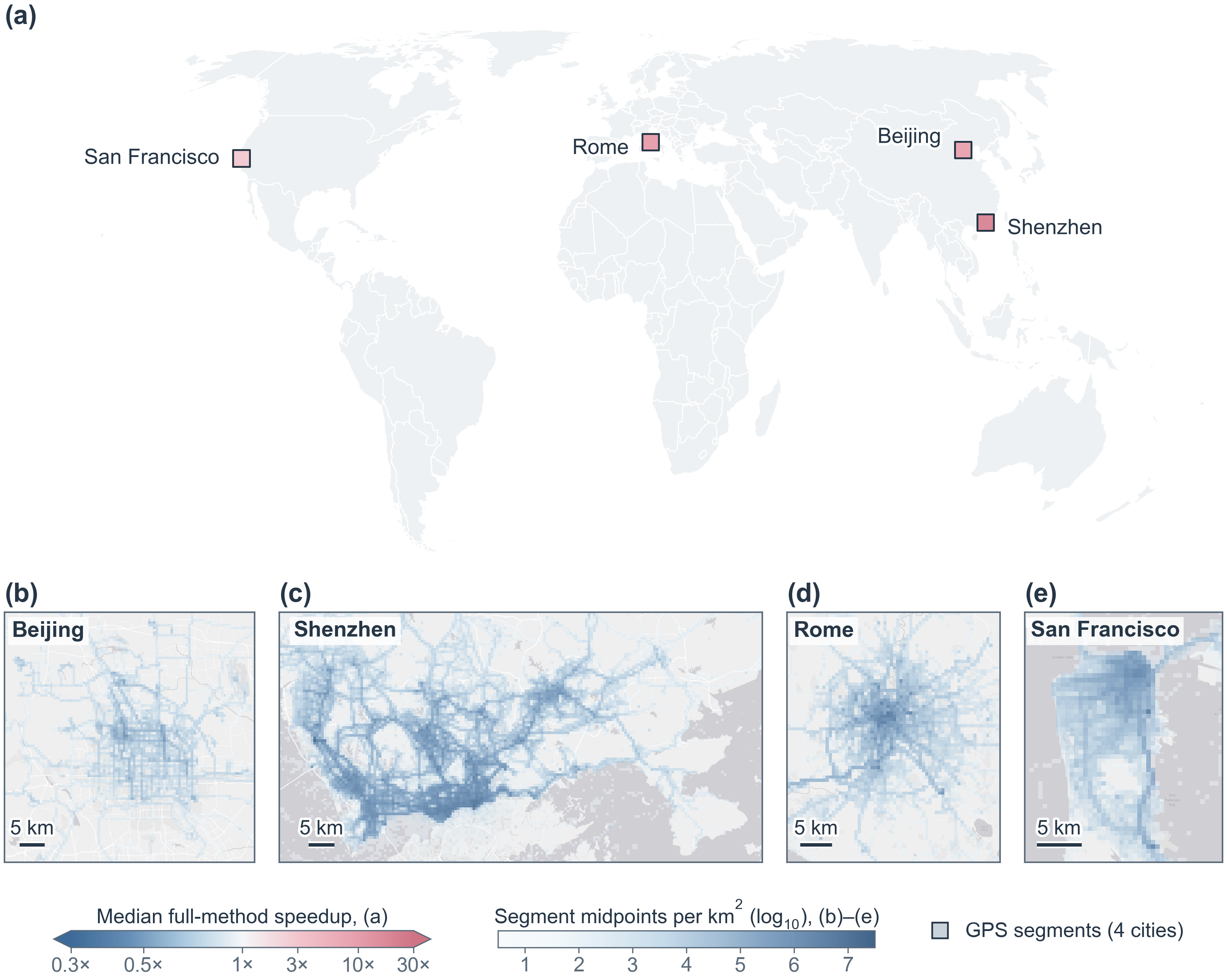}
  \vgap
  \caption{Spatial distribution and segment density of the four urban trajectory corpora: (a)~study cities colored by median semantic QRQ speedup, and (b)--(e)~trajectory midpoint density ($500\text{\,m}$ grid, $\log_{10}\text{km}^{-2}$) in Beijing, Shenzhen, Rome, and San Francisco. Basemaps: Natural Earth and Esri/\copyright{}~OpenStreetMap.}
  \Description{World map marking San Francisco, Rome, Beijing, and Shenzhen colored by median speedup, above four city density maps on a 500 m grid with 5 km scale bars.}
  \label{fig:study_area}
\end{figure}

%% Table 1: Corpora used in the experiments (four cities).
\begin{table}[!htp]
  \caption{Summary of the Four Urban Trajectory Datasets}
  \label{tab:corpora}
  \begin{minipage}{\columnwidth}
  \centering\footnotesize
  \setlength{\tabcolsep}{3pt}
  \begin{tabularx}{\columnwidth}{@{}l l >{\raggedright\arraybackslash}X l l r >{\raggedright\arraybackslash}X@{}}
    \toprule
    Dataset & City & Source & Period & Record type & Segments & Semantic labels \\
    \midrule
    GeoLife & Beijing & GeoLife 1.3~\cite{zheng2008understanding,zheng2010geolife} & 2007--2012 & GPS segment & 3{,}970{,}310 & Transport mode labeled by 69 users (11 modes in 4 groups) \\
    Shenzhen taxi & Shenzhen & Municipal open-data platform & 18--26 Apr 2011 & GPS segment & 161{,}752{,}392 & Occupancy; drop-off OSM key and value \\
    Rome taxi & Rome & CRAWDAD roma/taxi~\cite{bracciale2014roma} & Feb 2014 & GPS segment & 19{,}911{,}337 & Segment-end OSM key and value \\
    SF Cabspotting & San Francisco & CRAWDAD epfl/mobility~\cite{piorkowski2009cabspotting} & 2008 & GPS segment & 9{,}857{,}974 & Occupancy; loaded segment-end OSM key and value \\
    \bottomrule
  \end{tabularx}
  \end{minipage}
\end{table}

\subsection{Spatial--Temporal QRQ Speedup at City Scale}
\label{sec:res-pure}

For spatial--temporal queries without semantic filters, the proposed QRQ framework (i.e., KD-tree, packed R-tree, and TB-tree variants) achieves substantial speedups over classical baselines across all four datasets (Table~\ref{tab:pure-spatial}). Under the ideal QRAM model, 105 of 108 configurations exceed $1\times$ speedup, yielding an overall median of $31.2\times$. Shenzhen achieves the highest median speedup ($73.0\times$), followed by Rome ($59.1\times$), Beijing ($29.1\times$), and San Francisco ($8.14\times$). These results confirm QRQ's ability to accelerate trajectory retrieval across distinct urban mobility regimes while revealing marked cross-city variation.

\begin{figure}[!htp]
      \centering
      \IfFileExists{figures/fig_spatiotemporal_trees.png}{%
        \includegraphics[width=\linewidth]{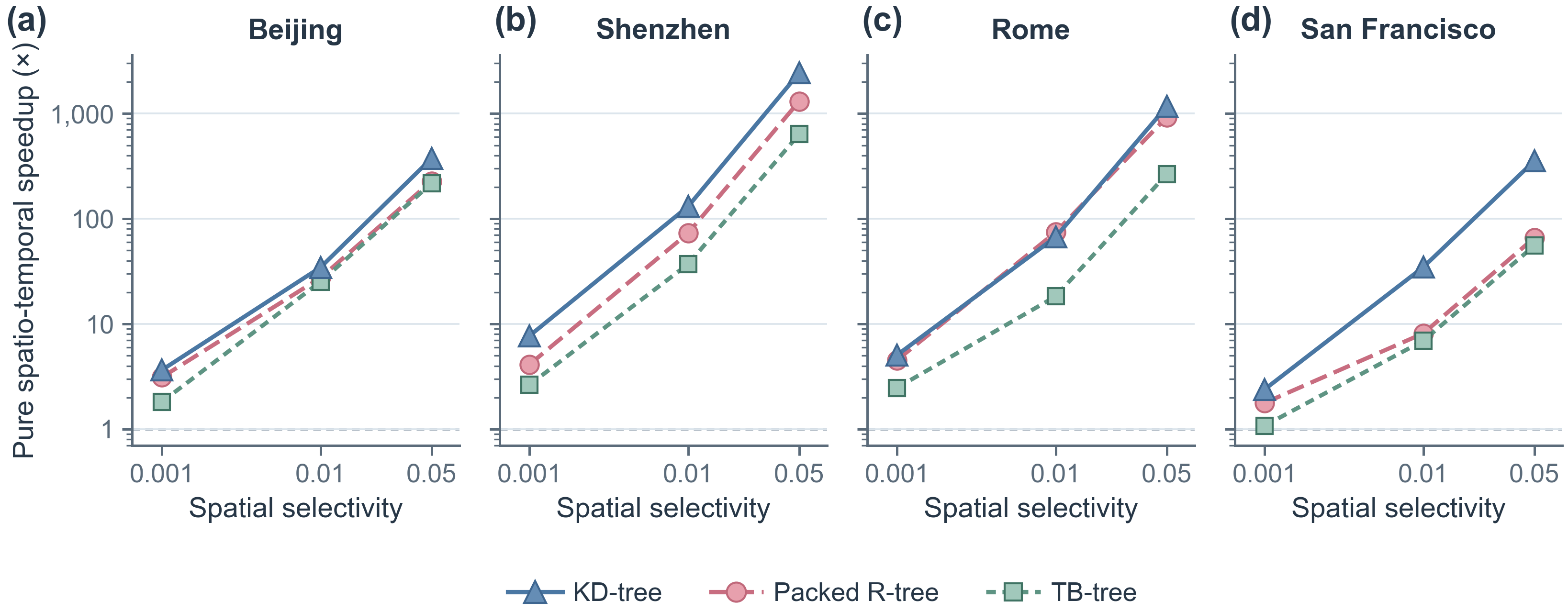}}{%
        \fbox{\parbox[c][0.3\textheight][c]{0.95\linewidth}{\centering\texttt{figures/fig\_spatiotemporal\_trees.png} (figure file not yet copied)}}}
      \caption{Spatial--temporal QRQ speedup across target selectivities ($0.1\%$, $1\%$, and $5\%$) for KD-tree, packed R-tree, and TB-tree in (a)~Beijing, (b)~Shenzhen, (c)~Rome, and (d)~San Francisco (log scale; dashed line marks $1\times$).}
      \Description{Four log-log line charts for Beijing, Shenzhen, Rome, and San Francisco showing spatial-temporal speedup rising across 0.1\%, 1\%, and 5\% selectivities for KD-tree, packed R-tree, and TB-tree.}
      \label{fig:spatiotemporal-trees}
    \end{figure}

As shown in Fig.~\ref{fig:spatiotemporal-trees}, all three QRQ variants benefit substantially from increasing query selectivity. The pooled median speedup rises from $3.22\times$ at $0.1\%$ to $32.2\times$ at $1\%$ and $311\times$ at $5\%$. Across index structures, the KD-tree achieves the highest overall median ($42.0\times$), followed by the packed R-tree ($28.3\times$) and TB-tree ($17.6\times$). The KD-tree performs particularly strongly in Shenzhen ($131\times$), whereas the packed R-tree slightly outperforms the KD-tree in Rome ($74.6\times$ versus $67.1\times$). These differences align with established spatial indexing principles: KD-trees partition multidimensional space into disjoint cells, R-trees group objects via potentially overlapping MBRs, and TB-trees prioritize trajectory continuity~\cite{bentley1975multidimensional,guttman1984r,pfoser2000novel}. Candidate-region organization therefore remains decisive even when retrieval is quantum-assisted.

The structural properties of each tree explain these performance patterns. Specifically, a KD-tree recursively partitions the spatial--temporal domain into disjoint regions, reducing redundant traversal and producing compact candidate frontiers for well-distributed segments~\cite{bentley1975multidimensional}. By contrast, a packed R-tree clusters nearby segments into MBRs whose boundary overlap can inflate candidate counts~\cite{guttman1984r,beckmann1990rstar}, while a TB-tree preserves trajectory identity and temporal contiguity at the cost of looser spatial bounding boxes when consecutive segments span wide distances~\cite{pfoser2000novel}. Nevertheless, no single tree dominates universally, as evidenced by the packed R-tree's lead in Rome; QRQ efficiency is governed jointly by trajectory geometry, index topology, and query selectivity.

    \begin{table}[!htp]
      \caption{Spatial--Temporal QRQ Speedup across the Four Cities}
      \label{tab:pure-spatial}
      \begin{minipage}{\columnwidth}
      \centering\footnotesize
      \setlength{\tabcolsep}{4.5pt}
      \begin{tabular}{@{}lrrrrrrrr@{}}
        \toprule
        \multirow{2}{*}{Dataset} &
        \multirow{2}{*}{${>}1\times$} &
        \multirow{2}{*}{Median} &
        \multirow{2}{*}{$0.1\%$} &
        \multirow{2}{*}{$1\%$} &
        \multirow{2}{*}{$5\%$} &
        \multicolumn{3}{c}{QRQ Variants} \\
        \cmidrule(lr){7-9}
        & & & & & &
        KD-tree & R-tree & TB-tree \\
        \midrule
        Beijing
        & 27/27 & 29.1 & 3.12 & 29.1 & 235
        & 34.5 & 27.5 & 25.2 \\
        Shenzhen
        & 27/27 & 73.0 & 4.11 & 73.0 & 899
        & 131 & 73.0 & 37.1 \\
        Rome
        & 27/27 & 59.1 & 4.54 & 59.1 & 450
        & 67.1 & 74.6 & 18.3 \\
        San Francisco
        & 24/27 & 8.14 & 1.57 & 8.14 & 65.9
        & 34.7 & 8.14 & 6.93 \\
        \addlinespace
        \textbf{All four}
        & \textbf{105/108} & \textbf{31.2}
        & \textbf{3.22} & \textbf{32.2} & \textbf{311}
        & \textbf{42.0} & \textbf{28.3} & \textbf{17.6} \\
        \bottomrule
      \end{tabular}
      \par\medskip\raggedright\footnotesize
      \emph{Note:} Values report median classical-to-quantum model I/O ratios under amplitude amplification ($\eta > 1\times$ indicates ideal-QRAM advantage) across 27 configurations per city (3 indexes $\times$ 3 query axes $\times$ 3 selectivities; 108 total).
      \end{minipage}
    \end{table}

The observed acceleration reflects the complementary roles of classical spatial indexing and quantum search. Classical indexes narrow the search space through geometric pruning~\cite{guttman1984r,beckmann1990rstar}, while quantum superposition and amplitude amplification reduce the oracle evaluations needed to isolate qualifying candidates~\cite{grover1997quantum,montanaro2016quantum}. Higher query selectivity increases the match fraction $k/m$ within candidate frontiers, lowering quantum amplification overhead. Conversely, narrow windows intersecting overlapping MBRs can leave large candidate sets with few true matches, limiting speedup. Importantly, all reported values represent modeled data-access savings under the ideal QRAM abstraction~\cite{giovannetti2008quantum,liu2024quantumbptree} rather than physical hardware runtimes.

Although these results show strong potential for geometric range queries, practical trajectory retrieval frequently imposes semantic constraints on transport modes, activities, or place categories~\cite{cong2012trajectorykeyword,zheng2017activitykeyword}. Because semantic filtering reduces the qualifying match count $k_S$, it can erode quantum advantage unless the index simultaneously supports semantic pruning and internal-node witnesses. We next examine how categorical predicates and LLM-enriched place representations shape QRQ performance.

\subsection{Semantic QRQ with LLM-Enriched Place Summaries}
\label{sec:res-semantic}

Extending QRQ with semantic predicates introduces joint geometric--semantic filtering (Section~\ref{sec:methodology}). As summarized in Table~\ref{tab:results}, semantic QRQ achieves speedups above $1\times$ in $1{,}216$ of $1{,}458$ configurations ($83.4\%$) across the four datasets. Shenzhen records the highest median speedup ($17.3\times$), followed by Rome ($9.57\times$), Beijing ($7.95\times$), and San Francisco ($2.68\times$). Although lower than the corresponding spatial--temporal-only medians, these results confirm that QRQ retains substantial advantage under semantic constraints.

\begin{table}[!htp]
  \caption{Semantic QRQ Performance across Corpora and Predicate Layers}
  \label{tab:results}
  \begin{minipage}{\columnwidth}
  \centering\small
  \begin{tabular}{@{}lrrrrrr@{}}
    \toprule
    Dataset and predicate group & Cells & ${>}1\times$ & Median ($\times$) & Paired spatial ($\times$) & Retention $\phi$ & Median $\sigma_{\mathrm{sem}}$ \\
    \midrule
    Beijing GeoLife, all modes & 324 & 284 & 7.95 & 29.1 & 0.435 & 0.334 \\
    \addlinespace
    Shenzhen taxi, all predicates & 351 & 313 & 17.3 & 73.0 & 0.448 & 0.329 \\
    \quad occupancy (L1) & 54 & 54 & 52.4 & & 0.700 & \\
    \quad place type (L2) & 108 & 83 & 3.70 & & 0.048 & \\
    \quad fine category (L3) & 54 & 41 & 2.72 & & 0.036 & \\
    \quad disjunctions & 135 & 135 & 99.3 & & 0.762 & \\
    \addlinespace
    Rome taxi, all predicates & 378 & 334 & 9.57 & 59.1 & 0.248 & 0.138 \\
    \quad single trip label (L1) & 27 & 27 & 59.1 & & 1.000 & \\
    \quad place type (L2) & 108 & 91 & 8.02 & & 0.178 & \\
    \quad fine category (L3) & 108 & 87 & 5.41 & & 0.110 & \\
    \quad disjunctions & 135 & 129 & 16.6 & & 0.368 & \\
    \addlinespace
    San Francisco taxi, all predicates & 405 & 285 & 2.68 & 8.14 & 0.509 & 0.208 \\
    \quad occupancy (L1) & 54 & 46 & 6.38 & & 0.670 & \\
    \quad place type (L2) & 108 & 61 & 1.24 & & 0.189 & \\
    \quad fine category (L3) & 108 & 58 & 1.40 & & 0.145 & \\
    \quad disjunctions & 135 & 120 & 8.48 & & 0.827 & \\
    \bottomrule
  \end{tabular}
  \par\medskip\raggedright\footnotesize
  \emph{Note:} Each cell evaluates one predicate under a fixed corpus, tree, query axis, and selectivity ($1{,}216/1{,}458$ cells exceed $1\times$). Speedups report ideal-QRAM model I/O ratios; retention $\phi = \eta_{\mathrm{full}}/\eta_{\mathrm{sp}}$ compares against paired predicate-free windows (Table~\ref{tab:pure-spatial}).
  \end{minipage}
\end{table}

\begin{figure}[t]
  \centering
  \IfFileExists{figures/fig7_breakdowns.png}{%
    \includegraphics[width=\linewidth]{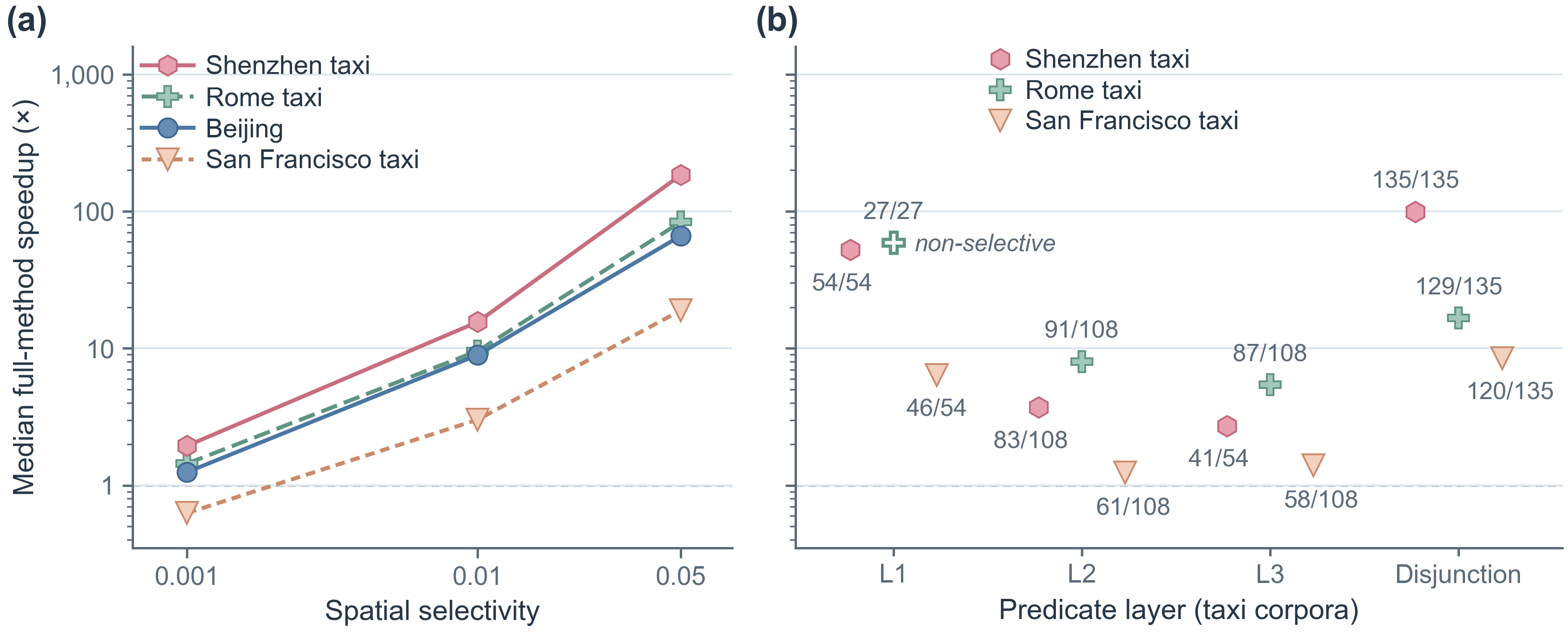}}{%
    \fbox{\parbox[c][0.3\textheight][c]{0.95\linewidth}{\centering\texttt{figures/fig7\_breakdowns.png} (figure file not yet copied)}}}
  \caption{Semantic QRQ speedup breakdowns (log scale; dashed line marks $1\times$): (a)~corpus-level median speedup across spatial selectivities ($0.1\%$, $1\%$, and $5\%$), and (b)~median speedup and ${>}1\times$ cell counts across predicate layers (L1--L3 and disjunctions) on the three taxi corpora.}
  \Description{Two log-scale panels showing (a) median semantic QRQ speedup rising with spatial selectivity across all four cities and (b) median speedups with win fractions across L1, L2, L3, and disjunction layers for the three taxi datasets.}
  \label{fig:breakdowns}
\end{figure}

The impact of semantic filtering varies markedly with predicate specificity. As shown in Fig.~\ref{fig:breakdowns}(b), broad mobility attributes preserve stronger quantum advantages than fine-grained place categories. In Shenzhen, for instance, occupancy (L1) queries achieve a median speedup of $52.4\times$, whereas place-type (L2) and fine-category (L3) queries drop to $3.70\times$ and $2.72\times$, respectively; similar reductions appear in Rome and San Francisco. Conversely, category disjunctions restore high match density and recover speedups of $99.3\times$ in Shenzhen, $16.6\times$ in Rome, and $8.48\times$ in San Francisco. These results indicate that narrow predicates reduce qualifying answer counts faster than upper-tree pruning shrinks candidate slots, echoing classical spatial--keyword indexing findings on joint spatial--semantic organization~\cite{cong2012trajectorykeyword,zheng2017activitykeyword}.

\begin{figure}[!htp]
  \centering
  \includegraphics[width=\linewidth]{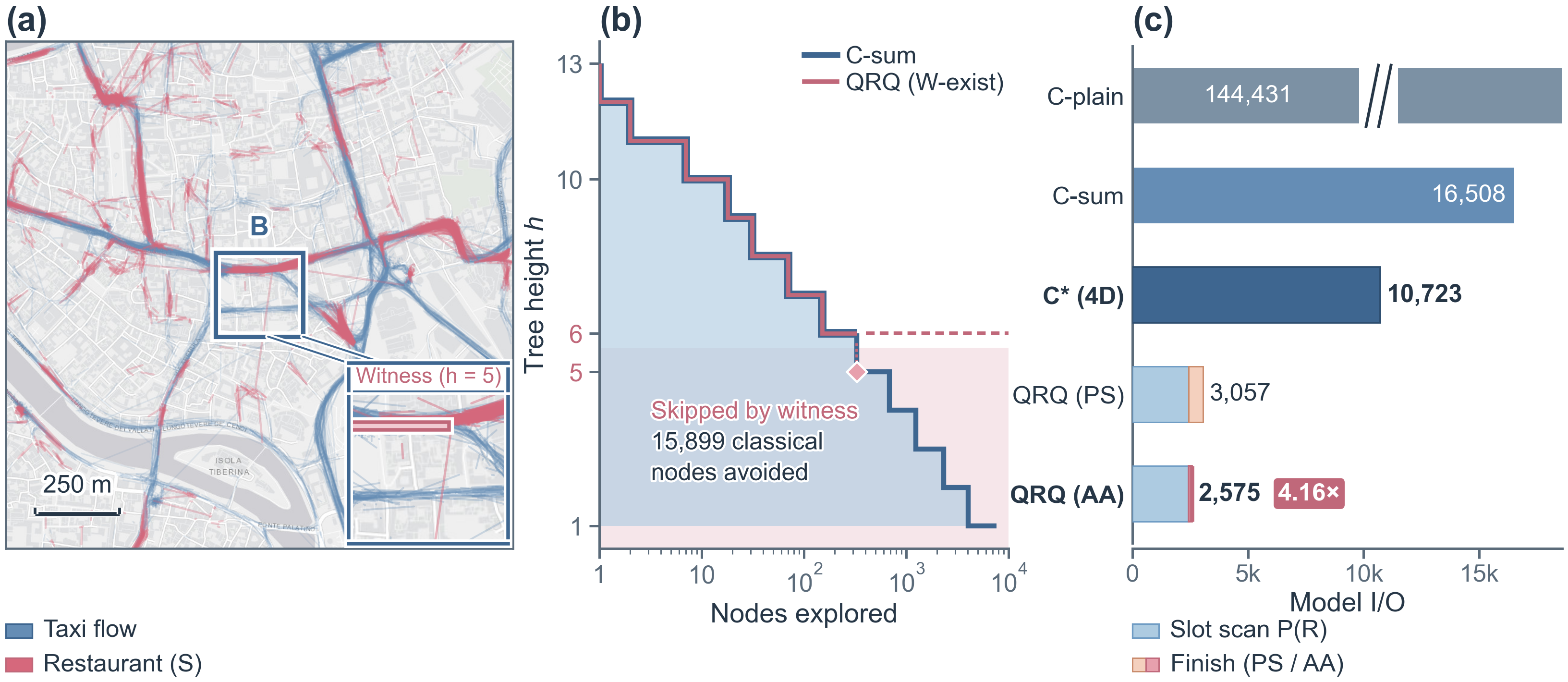}
  \vgap
  \caption{Execution anatomy of a Rome restaurant query on the packed R-tree ($\rho = 1\%$): (a)~query window $B$ and internal existence witness ($h = 5$), (b)~traversal stopping profile across 13 tree levels, and (c)~modeled I/O across classical baselines (C) and QRQ variants (QRQ). Basemap: Esri/\copyright{}~OpenStreetMap.}
  \Description{Three-panel breakdown of a Rome restaurant query: (a) street map showing taxi flows, query box B, and witness inset, (b) step chart of nodes explored by tree height, and (c) horizontal bar chart comparing modeled I/O costs.}
  \label{fig:anatomy}
\end{figure}

Spatial selectivity likewise governs semantic QRQ efficiency. Figure~\ref{fig:breakdowns}(a) shows that median semantic speedups rise monotonically from $0.1\%$ to $5\%$ selectivity across all four cities: from $1.94\times$ to $185\times$ in Shenzhen, $1.44\times$ to $83.7\times$ in Rome, $1.25\times$ to $66.4\times$ in Beijing, and $0.63\times$ to $19.0\times$ in San Francisco. Combining narrow spatial windows with selective semantic predicates leaves too few matches to amortize quantum state-preparation overhead, whereas broader spatial windows and multi-category disjunctions sustain strong speedups through higher match fractions and internal-node witnesses.

Figure~\ref{fig:anatomy} illustrates this witness mechanism on a representative Rome restaurant query. Classical geometric and category pruning isolates candidate branches, while an internal semantic existence witness at tree height $h = 5$ enables QRQ to halt traversal early without descending into $15{,}899$ lower-level nodes. Consequently, modeled I/O drops from $16{,}508$ for the summary-aware classical tree ($C_{\mathrm{sum}}$) and $10{,}723$ for the strongest four-dimensional classical index ($C^{\star}$) down to $2{,}575$ under QRQ with amplitude amplification ($4.16\times$ speedup). Quantum advantage thus stems from coupling coherent candidate search with early witness-based tree stopping rather than from amplitude amplification alone~\cite{grover1997quantum}.

In summary, semantic QRQ exhibits a clear trade-off between predicate specificity and retrieval acceleration. Broad categorical predicates and internal existence witnesses preserve a large share of the spatial--temporal speedup, whereas highly selective predicates increase amplification overhead. Offline LLM-enriched place summaries expand expressive natural-language querying, and their execution efficiency is maximized when intents compile into witness-supporting categorical predicates.

\subsection{Implications of Quantum Advantage in Trajectory Data Analysis}
\label{sec:res-implications}

The preceding experiments reveal that quantum advantage in trajectory retrieval is spatially heterogeneous rather than uniform across urban environments. Here, we examine this heterogeneity in an urban computing context, focusing on its implications for trajectory data analysis.

\begin{figure}[t]
  \centering
  \IfFileExists{figures/fig5_spatial_speedup.png}{%
    \includegraphics[width=\linewidth]{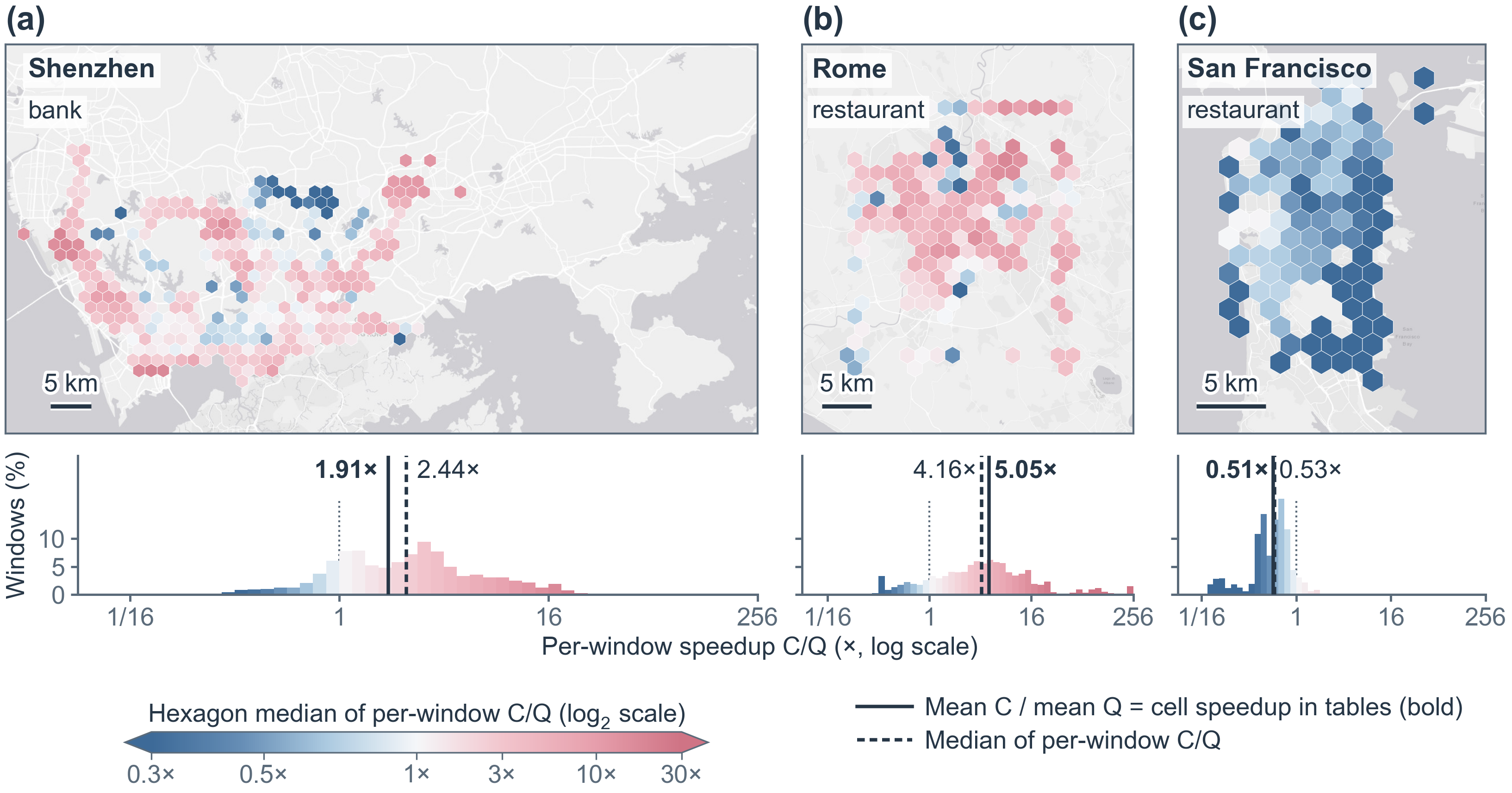}}{%
    \fbox{\parbox[c][0.36\textheight][c]{0.95\linewidth}{\centering\texttt{figures/fig5\_spatial\_speedup.png} (figure file not yet copied)}}}
  \caption{Intra-urban spatial heterogeneity of semantic QRQ speedup ($C^{\star}/Q$, packed R-tree, $\rho = 1\%$) across $1.5\text{\,km}$ hexagonal grids (top) and per-window distributions (bottom; solid line: mean-I/O ratio, dashed line: median) for (a)~Shenzhen banks, (b)~Rome restaurants, and (c)~San Francisco restaurants. Basemap: Esri/\copyright{}~OpenStreetMap.}
  \Description{Three city hex-bin speedup maps paired with log-scale per-window speedup histograms for Shenzhen banks, Rome restaurants, and San Francisco restaurants.}
  \label{fig:spatialspeedup}
\end{figure}

As shown in Fig.~\ref{fig:spatialspeedup}, QRQ yields very different speedup patterns across query locations within the same city. For example, the packed R-tree achieves a $5.05\times$ speedup for restaurant queries in Rome and $1.91\times$ for bank queries in Shenzhen, but falls below the classical baseline for restaurant queries in San Francisco ($0.51\times$). Consistent with our companion multi-city audit of priced hybrid quantum range queries~\cite{liu2026scalereversal}, computational advantage emerges unevenly where continuous fleet trajectories accumulate and consolidate inside index subtrees---concentrating around high-throughput transit hubs, dense street intersections, and commercial subcenters---and can reverse across query window scales. This spatial heterogeneity underscores the need to adapt QRQ strategies to local urban morphology and data density rather than assuming a universal quantum advantage.

\begin{figure}[t]
  \centering
  \IfFileExists{figures/fig6_results_core.png}{%
    \includegraphics[width=\linewidth]{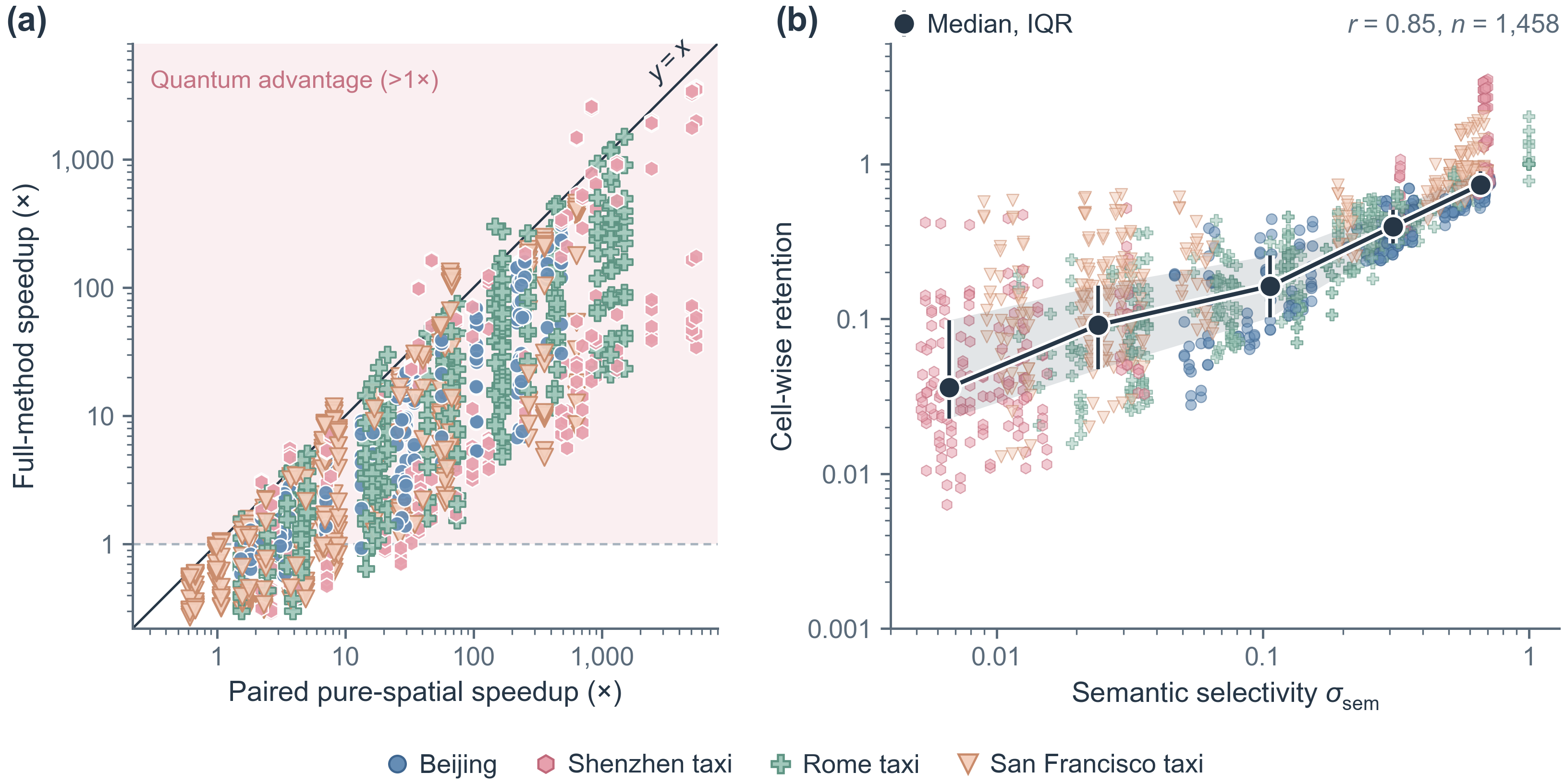}}{%
    \fbox{\parbox[c][0.3\textheight][c]{0.95\linewidth}{\centering\texttt{figures/fig6\_results\_core.png} (figure file not yet copied)}}}
  \caption{Semantic QRQ speedup retention across all $1{,}458$ configurations (log--log axes): (a)~full-method versus paired spatial--temporal speedup ($y = x$ indicates full retention; dashed line marks $1\times$), and (b)~cell-wise retention $\phi$ versus semantic selectivity $\sigma_{\mathrm{sem}}$ ($r = 0.85$, binned medians and IQRs in black).}
  \Description{Two log-log scatter plots across 1,458 cells showing (a) full-method speedup versus paired spatial-only speedup and (b) positive correlation (r = 0.85) between speedup retention and semantic selectivity.}
  \label{fig:results}
\end{figure}

Beyond local spatial variation, Fig.~\ref{fig:results} compares semantic QRQ against paired spatial--temporal performance across all $1{,}458$ configurations. Most configurations remain above the $1\times$ threshold, and speedup retention $\phi$ correlates strongly with semantic selectivity ($r = 0.85$ in log--log space), confirming that predicates with higher semantic match density preserve more of the geometric speedup. Effective semantic indexing should therefore prioritize representations that admit internal-node existence witnesses; in particular, compiling natural-language intents into structured taxonomy predicates provides a more witness-friendly execution path than relying solely on record-level embedding similarity.

These findings point to potential applications in exploratory urban analytics. Over massive mobility archives, QRQ can accelerate repeated spatial--temporal--semantic range queries for corridor monitoring, activity-pattern discovery, and service-catchment analysis~\cite{zheng2015trajectory}, while offline LLM-enriched summaries bridge natural-language requests with deterministic database predicates. Nevertheless, because selective predicates, MBR overlap, and classical output materialization can offset quantum gains under ideal QRAM assumptions~\cite{grover1997quantum,giovannetti2008quantum}, future systems should incorporate adaptive classical--quantum query planners that route each workload to the lower-cost execution regime.

\section{Discussion}
\label{sec:Discussion}

The experimental results from this paper position QRQ as a hybrid quantum-classic computing layer connecting spatial--temporal indexing, LLM-assisted semantic retrieval, and quantum search. Based on the lessons learned, two broader themes deserves particular attention in future research.

\subsection{Large-Scale Human Trajectory Analysis}

Large-scale mobility trajectory archives enable fine-grained investigation of urban human movement, activity patterns, and human-environment interactions. Recent trajectory-indexing studies show that physical data layout and trajectory segmentation critically shape query performance~\cite{schoemans2024mgist}. QRQ extends this finding by attaching quantum candidate search directly to classical tree topologies without altering their spatial organization, offering potential speedups for workloads requiring repeated multi-window filtering and ranger querying.

At the same time, larger archive volume alone does not guarantee stronger quantum speedup, as evidenced by the presented cross-city and cross-predicate variation in our experiments. Moreover, mobility inferences are sensitive to data-source selectivity and spatial aggregation scales~\cite{hsu2024mobility}. Specifically, faster retrieval cannot compensate for demographic sampling bias, incomplete fleet coverage, or uncertain activity labels. Therefore, future research should pair adaptive classical--quantum query optimization with representative mobility sampling, privacy safeguards, and end-to-end workflow benchmarking.

\subsection{Implications for Urban Planning and Analytics}

Urban planning increasingly draws on trajectory records to evaluate transport demand, service accessibility, and built-environment vitality~\cite{wang2025urbandynamics,chen2025mobility}. Within exploratory planning workflows, semantic QRQ and offline LLM-enriched place summaries can allow planners to query movement around transit hubs, commercial corridors, or neighborhood amenities in natural language while retaining exact spatial--temporal filtering.

However, computational efficiency should not be confused with planning effectiveness. Under the uncertain geographic context problem (UGCoP)~\cite{kwan2012ugcop}, a spatial--temporal query window is not merely a retrieval parameter; it simultaneously defines the operational analytical context used to estimate traffic conditions or environmental exposure. As demonstrated in our companion multi-city study on scale reversal in hybrid quantum range queries~\cite{liu2026scalereversal}, retrieval cost ordering varies systematically with window extent: optimizing for relative quantum-to-classical speedup favors wide, multi-hour windows that can inflate estimation error across heterogeneous vehicle fleets, whereas minimizing absolute quantum cost favors narrow windows that disproportionately exclude secondary streets far from arterial corridors and functional POI centers. 

Planning scholarship likewise emphasizes that mobility-based indicators must account for socio-spatial inequality and gaps between observed travel and realized accessibility~\cite{rammert2025mobility,hsu2024mobility}. Because QRQ accelerates predicate matching without resolving contextual scale validity or spatial coverage equity, urban planning workflows should adopt a task-first evaluation protocol~\cite{liu2026scalereversal}. Specifically, one can consider locking substantively justified window scales, spatial-coverage floors, and distance-decay weights before invoking hybrid classical--quantum optimization, and integrating retrieval outputs with conventional GIS and participatory planning frameworks.

\section{Conclusion}
\label{sec:conclude}

This paper presented QRQ, a hybrid quantum--classical framework for spatial--temporal--semantic trajectory retrieval with LLM-enriched place summaries. To the best of author's knowledge, QRQ is the first of this kind hybrid quantum computing frameworks designed for multimodal trajectory data retrievel. By coupling classical geometric pruning with QRAM-based quantum search, QRQ extends KD-tree, packed R-tree, and TB-tree indexes to prepare qualifying records in quantum superposition without explicit classical enumeration. Across four urban trajectory datasets from Beijing, Shenzhen, Rome, and San Francisco, QRQ achieves a median $31.2\times$ speedup for spatial--temporal queries ($105/108$ configurations ${>}1\times$) under the ideal QRAM model, and preserves quantum advantage in $83.4\%$ of $1{,}458$ semantic QRQ configurations.

Experiment results shows that quantum advantage is determined jointly by index topology, query selectivity, and internal-node semantic existence witnesses. While broad windows and witness-supporting categorical predicates retain substantial speedups, highly selective predicates, MBR overlap, and spatially uneven urban fleet distributions can diminish or reverse retrieval gains. Designing spatial indexes, witness-friendly semantic representations, and adaptive classical--quantum query planners in concert, offers a principled path toward quantum-enabled geospatial databases, pending practical QRAM hardware and end-to-end system validation.

\begin{acks}
This work is supported by
(1) the Start-Up Grant (SUG) project ``Geospatial Artificial Intelligence for Climate Resilient Urban Environment'' from the National University of Singapore (E-109-00-0036-01); and
(2) the project ``Assessing Urban Flood Resilience against Climate Extreme with GeoAI in Southeast Asia,'' funded by the Singapore Ministry of Education Academic Research Fund Tier~1 (A-8004907-00-00).
\end{acks}

\bibliographystyle{ACM-Reference-Format}
\bibliography{literature}
 
\end{document}